\documentclass[letterpaper]{article} 
\usepackage{aaai2027}  
\usepackage[hyphens]{url}  
\usepackage{graphicx} 
\usepackage{natbib}  
\usepackage{caption} 
\usepackage{algorithm}
\usepackage{algorithmic}
\usepackage[switch]{lineno}
\usepackage{amsfonts}
\usepackage{multirow}
\usepackage{xcolor}
\usepackage{amsmath}

\usepackage{newfloat}
\usepackage{listings}
\DeclareCaptionStyle{ruled}{labelfont=normalfont,labelsep=colon,strut=off} 
\floatstyle{ruled}
\newfloat{listing}{tb}{lst}{}
\floatname{listing}{Listing}

\usepackage{booktabs}

\title{EchoPed-Agent: A Traceable Multi-Agent Framework for Pediatric Echocardiography Diagnosis}
\author {
    Bo Xu\textsuperscript{\rm 1},
    Quanhao Zhu\textsuperscript{\rm 1},
    Rui Lin\textsuperscript{\rm 1},
    Boling Zhu\textsuperscript{\rm 1},
    Jiuyan Sun\textsuperscript{\rm 1},
    Xinyu Wang\textsuperscript{\rm 1},
    Hongfei Lin\textsuperscript{\rm 1},
    Feng Xia\textsuperscript{\rm 2}\corresponding
}
\affiliations {
    \textsuperscript{\rm 1}Dalian University of Technology, China\\
    \textsuperscript{\rm 2}RMIT University, Australia\\
    \{boxu,hflin\}@dlut.edu.cn, zhuqh19@gmail.com, \{lr983088162,2093145195,20212241148\}@mail.dlut.edu.cn, SinsapZ@outlook.com, f.xia@ieee.org
}

\begin{document}

\maketitle

\begin{abstract}
Pediatric cardiovascular diseases drive high childhood mortality, which can be significantly mitigated through early echocardiography screening, with Left Ventricular Ejection Fraction (LVEF) as the key indicator. However, due to the vast differences in data characteristics and diagnostic pipeline between pediatric and adult echocardiography, existing mainly adult-specific methods cannot be directly transferred. Current end-to-end deep learning regression and vision-language foundation models function as an opaque "black box". They suffer from the "regression to the mean" phenomenon, limiting their sensitivity to severe systolic dysfunction and reducing clinical traceability. To address these challenges, we propose EchoPed-Agent, a traceable multi-agent framework tailored for pediatric echocardiography. EchoPed-Agent constructs an automated diagnostic pipeline driven by Large Language Models. It utilizes a domain-adapted Segment Anything Model 3 to extract high-precision left ventricular masks from dual-view (A4C and PSAX) videos. The system then rigorously applies the clinical gold-standard $5/6$ Area-Length method for LVEF calculation, complemented by a data-driven linear calibration to correct systematic 2D imaging biases. Finally, specialized AI agents collaboratively analyze the quantitative data and cardiac cycle curves to generate an evidence-based diagnostic report. Evaluated on the EchoNet-Pediatric dataset, EchoPed-Agent achieves state-of-the-art performance. By seamlessly integrating precise physical computation with multi-agent reasoning, this framework overcomes the regression to the mean trap, ensuring both robust diagnostic accuracy and clinical traceability.
\end{abstract}

\begin{links}
    \link{Code}{https://github.com/zhuqh19/EchoPed-Agent}
\end{links}

\section{Introduction}


Pediatric cardiovascular diseases remain a primary driver of high childhood mortality globally\cite{deng2025evaluating}. However, this severe crisis can be significantly mitigated through early echocardiography screening. Within these clinical assessments, the precise quantification of left ventricular size and systolic function, particularly the LVEF, forms the core of critical medical decision-making \cite{reddy2023video,lopez2010recommendations,zhang2026enhanced}. Furthermore, clinical diagnostic methods in pediatric echocardiography differ fundamentally from adult practices, requiring specialized imaging views and distinct quantification protocols to accurately assess special anatomical structures\cite{ash2021pediatric}. While current automated diagnostic models perform well in adult echocardiography, directly deploying them for pediatric diagnosis often leads to substantial inaccuracies, because children exhibit immense variability in cardiac anatomy, heart rates, and body sizes \cite{reddy2023video,zhang2026multimodal}. Consequently, to overcome the challenge above, there is an urgent need for a pediatric-tailored automated diagnostic framework with high precision and clinical interpretability.

\begin{figure}[!ht]
	\centering
    \includegraphics[width=\linewidth]{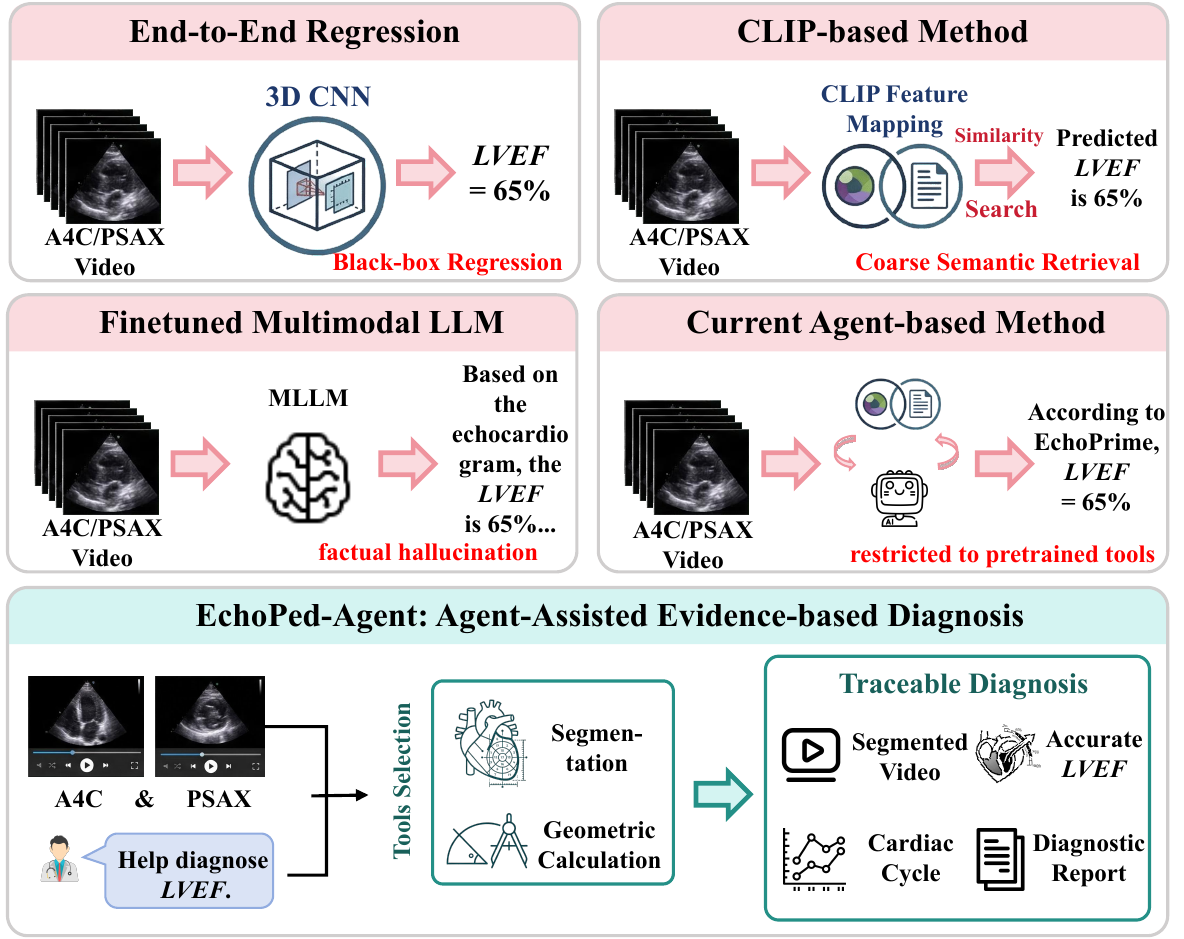}
	\caption{Comparison of different paradigms for automated Left Ventricular Ejection Fraction (LVEF) diagnosis.}
	\label{fig_introduction}
\end{figure}

Regarding the automated diagnosis of echocardiogram, early research mostly attempts to rely on end-to-end deep learning regression methods for prediction (e.g., EchoNet based on the R2Plus1D model\cite{reddy2023video,tran2015learning}). With the rise of vision-language foundation models, the ultrasound domain has also seen the emergence of numerous models based on the CLIP\cite{radford2021learning}, such as EchoCLIP\cite{Christensen2024,Ouyang2020} and EchoPrime\cite{vukadinovic2026comprehensive}. However, these end-to-end black-box methods not only lack clinical interpretability and interactivity, but also universally suffer from a severe "regression to the mean" phenomenon. This makes them highly insensitive to detecting severe systolic dysfunction, rendering it difficult for them to earn the trust of clinicians. On the other hand, with continuous breakthroughs in the performance of large language models (LLMs)\cite{singh2025openai,team2023gemini,bai2025qwen3}, various medical multimodal large models have successively emerged\cite{li2023llava,xu2025lingshu}. This trend extends to the field of echocardiography diagnosis such as EchoGPT\cite{xu2025echogpt}. Despite demonstrating powerful semantic understanding capabilities, these generative models still exhibit severe factual hallucinations and opaque reasoning processes when faced with rigorous quantitative medical analysis. In recent years, the Agent concept, represented by the ReAct framework\cite{yao2022react}, has provided a new perspective for solving this pain point. Research on numerous medical agents has proven that endowing models with the ability to autonomously invoke external tools can significantly reduce hallucinations and greatly enhance the interpretability of the reasoning process\cite{zhao2026ai,hu2025landscape,li2024mmedagent,su2026difficulty}, which highly aligns with the rigorous workflow of medical diagnosis. Following this trend, agent-based frameworks like Echo-CoPilot\cite{heidari2025echo} have recently been proposed for echocardiography. However, it is restricted to the orchestration of pretrained tools and fails to accommodate the unique diagnostic pipelines specific to pediatric patients.

To overcome the bottlenecks above, we propose the EchoPed-Agent framework, as illustrated in Figure \ref{fig_introduction}. Based on echocardiograms and instructions, the agent autonomously selects and invokes specialized diagnostic tools. Then another agent synthesizes the execution results from these tools to return the final response. This framework perfectly aligns with the standard clinical diagnostic workflow for pediatric echocardiography and innovatively proposes a method for calculating LVEF based on high-precision segmentation masks and the analytical resolution of geometric physical equations. This framework not only fundamentally improves diagnostic accuracy but also achieves a level of medical interpretability through transparent step-by-step diagnosis. The main innovations and contributions of this paper are as follows:

\begin{itemize}
    \item \textbf{First Agent-based framework for Pediatric Echocardiography Diagnosis:} EchoPed-Agent is the first multi-agent collaborative framework tailored for pediatric echocardiography. By integrating multimodal text and video inputs to autonomously invoke specialized diagnostic tools and generate evidence-based diagnostic reports, this work effectively fills a critical void in multi-agent applications for this domain.
    
    \item \textbf{Proposing a traceable diagnostic pipeline for $LVEF$ based on visual segmentation and geometric calculation:} Discarding the black-box paradigm of direct end-to-end numerical regression, this approach utilizes segmentation models to extract keyframe masks and strictly adheres to the 5/6 Area-Length method for LVEF calculation, which is the clinical gold standard in pediatrics. This mitigates the "regression to the mean" trap and guarantees the transparency of the dignostic process.
    
    \item \textbf{Achieving state-of-the-art performance in diagnostic accuracy:} Evaluated on the EchoNet-pediatric dataset, our framework yields superior performance across all key evaluation metrics. It demonstrates exceptionally high sensitivity and robustness in identifying and ranking severe ventricular systolic dysfunction.
\end{itemize}

\begin{figure*}[!ht]
	\centering
	\begin{minipage}{1.0\linewidth}
		\centering
		\includegraphics[width=\linewidth]{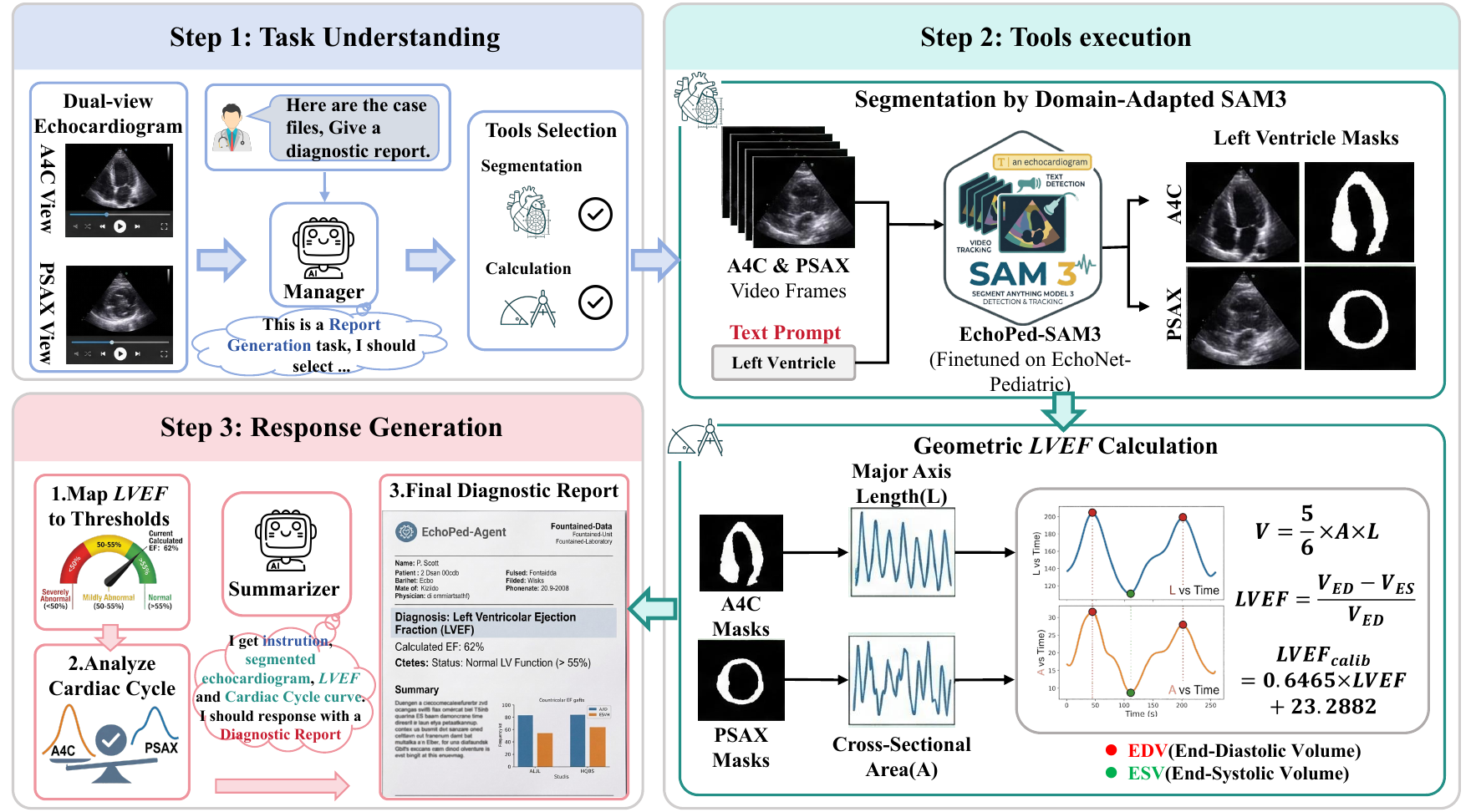}
	\end{minipage}
	\caption{Model framework of EchoPed-Agent.}
	\label{fig_framework}
\end{figure*}

\section{Method}

\subsection{Problem Formulation}


Given an instruction in natural language $Q$, along with dual-view echocardiography videos of the same pediatric patient as inputs, comprising an apical 4-chamber (A4C) video $V_{A4C}$ and a parasternal short-axis (PSAX) video $V_{PSAX}$, both containing $T$ frames. Our goal is to generate evidence-based responses by appropriately invoking existing tools tailored to the specific tasks outlined in the instruction. Detailed descriptions of the medical tasks and tools are provided in Table \ref{tab:tasks_tools}. Specifically, the final output comprises the following dimensions: First, the tool \textbf{segmentation} extracts the high-precision left ventricular masks $M_{A4C}$ and $M_{PSAX}$ to output the masked echocardiogram videos $V_{A4C-Seg}$ and $V_{PSAX-Seg}$.; Second, the tool \textbf{calculation} derives the cardiac cycle curves $L(t)$ and $A(t)$ by evaluating the major axis length $L$ from $M_{A4C}$ and the cross-sectional area $A$ from $M_{PSAX}$, explicitly annotating the end-diastole $t_{ED}$ and end-systole $t_{ES}$ keyframes (where $t \in [1,T]$). Using parameters above, it computes the end-diastolic volume $V_{ED}$ and end-systolic volume $V_{ES}$ via the 5/6 Area-Length method to output the final left ventricular ejection fraction (LVEF); Finally, the agent synthesizes the execution results from the invoked tools (or relies on internal knowledge for direct QA) to formulate an appropriate response $R$. This entire process is driven by a Manager and a Summarizer, all instantiated by GPT-4o\cite{hurst2024gpt} using distinct prompts.

\subsection{Model Framework of EchoPed-Agent}

The overall framework of the proposed EchoPed-Agent primarily consists of three core steps: Task Understanding, Tools execution, and Response Generation. As illustrated in Figure \ref{fig_framework}, we select a Report Generation case as an example, as it involves the invocation of all available tools. Specifically, the tool invocation process is facilitated by the Model Context Protocol (MCP), with detailed descriptions of each tool and the specific prompts for the Manager agent provided in the Appendix.

In \textbf{Step 1}, the system receives a natural language diagnostic instruction $Q$ from the user, along with dual-view echocardiography video inputs $V_{A4C}$ and $V_{PSAX}$. The LLM acts as the central scheduling agent Manager to parse the intent of the instruction and subsequently selects the appropriate diagnostic tools. As shown in Figure \ref{fig_framework}, the model selects both the segmentation and calculation tools.

In \textbf{Step 2}, we first employ EchoPed-SAM3, a domain-adaptive segmentation model we specifically fine-tuned for pediatric echocardiography, to perform frame-by-frame segmentation on both videos, obtaining high-precision left ventricular segmentation mask sequences $M_{A4C}(t)$ and $M_{PSAX}(t)$. To quantify the 2D morphological features of the ventricle, the system calculates the major axis of the best-fit ellipse for $M_{A4C}(t)$ as the length signal $L(t)$, and the sum of mask pixels for $M_{PSAX}(t)$ as the cross-sectional area signal $A(t)$, where $t \in [1,T]$ denotes the video frame sequence. To suppress the inherent noise fluctuations in ultrasound images and accurately locate the cardiac cycle, the system applies filtering, smoothing, and extremum detection to the extracted temporal signals $L(t)$ and $A(t)$. By identifying the peaks corresponding to end-diastole (ED) and the valleys corresponding to end-systole (ES), the system extracts multiple complete cardiac cycles across the entire video sequence and calculates the mean of the corresponding extrema within these cycles. This yields highly robust final representative morphological values $L_{ED}, L_{ES}$ and $A_{ED}, A_{ES}$. Given that the 5/6 Area-Length method has been demonstrated to be more reliable and accurate for evaluating systolic function specifically in pediatric populations, we subsequently employ it to respectively calculate the left ventricular end-diastolic volume $V_{ED}$ and end-systolic volume $V_{ES}$, thereby deriving the final left ventricular ejection fraction $LVEF$. Finally, considering the systematic biases inherent in 2D echocardiography diagnosis, a data-driven linear calibration is further applied to this calculated $LVEF$.

Finally, in \textbf{Step 3}, the execution results, the calculated quantitative values ($LVEF$, $V_{ED}$, $V_{ES}$) and the mask temporal variation curves with explicitly annotated $t_{ED}$ and $t_{ES}$ nodes, are transmitted to the Summarizer for synthesis. The Summarizer then generates a logically rigorous and well-substantiated traceable diagnostic report $R$. The overall agent framework is also illustrated in Algorithm \ref{alg:echoped}.

\begin{algorithm}[!ht]
    \caption{Pipeline of the EchoPed-Agent Framework}
    \label{alg:echoped}
    \textbf{Input}: User instruction $Q$, A4C video $V_{A4C} \in \mathbb{R}^{H \times W \times 3 \times T}$, PSAX video $V_{PSAX} \in \mathbb{R}^{H \times W \times 3 \times T}$\\
    \textbf{Output}: Masked videos $V_{A4C-Seg}$ and $V_{PSAX-Seg}$, Cardiac cycle curves $L(t)$ and $A(t)$, $LVEF$ value, Response $R$\\

    \vspace{-0.5cm}
    \begin{algorithmic}[1]
        \item[] \hrulefill 
        \item[] \textbf{Step 1: Task Understanding}
        \vspace{-0.2cm}
        \item[] \hrulefill
        \STATE $Tools \leftarrow \text{Manager}(Q)$
        \STATE Invoke the selected tools: \textbf{segmentation} and \textbf{calculation}.
        
        \vspace{-0.1cm}
        \item[] \hrulefill 
        \item[] \textbf{Step 2: Tools Execution}
        \vspace{-0.2cm}
        \item[] \hrulefill
        
        \item[] \textbf{2.1 Tool Segmentation Execution}
        \FOR{each frame $t \in [1, T]$}
            \STATE $M_{A4C}(t) \leftarrow \text{EchoPed-SAM3}(V_{A4C}(t))$
            \STATE $M_{PSAX}(t) \leftarrow \text{EchoPed-SAM3}(V_{PSAX}(t))$
            \STATE $L(t) \leftarrow \text{MajorAxisLength}(M_{A4C}(t))$ 
            \STATE $A(t) \leftarrow \text{CrossSectionalArea}(M_{PSAX}(t))$ 
        \ENDFOR
        \STATE Generate masked videos $V_{A4C-Seg}$ and $V_{PSAX-Seg}$.
        
        \vspace{0.2cm}
        \item[] \textbf{2.2 Tool Calculation Execution}
        \vspace{0.2cm}
        \STATE \textbf{Cardiac Cycle Localization via Signal Processing}
        \STATE $\hat{L}(t), \hat{A}(t) \leftarrow \text{Savitzky-Golay-Filter}(L(t), A(t))$ 
        \STATE $\{t_{ED}^{(i)}\} \leftarrow \text{FindPeaks}(\hat{L}(t), \hat{A}(t), \text{prominence}=10\%)$
        \STATE $\{t_{ES}^{(i)}\} \leftarrow \text{FindValleys}(\hat{L}(t), \hat{A}(t), \text{prominence}=10\%)$
        
        \vspace{0.1cm}
        \STATE $L_{ED} \leftarrow \frac{1}{K}\sum_{i=1}^{K} \hat{L}(t_{ED}^{(i)}), \quad L_{ES} \leftarrow \frac{1}{K}\sum_{i=1}^{K} \hat{L}(t_{ES}^{(i)})$
        \STATE $A_{ED} \leftarrow \frac{1}{K}\sum_{i=1}^{K} \hat{A}(t_{ED}^{(i)}), \quad A_{ES} \leftarrow \frac{1}{K}\sum_{i=1}^{K} \hat{A}(t_{ES}^{(i)})$
        
        \vspace{0.2cm}
        \STATE \textbf{LVEF Calculation and Calibration}
        \STATE $V_{ED} = \frac{5}{6} A_{ED} L_{ED}, V_{ES} = \frac{5}{6} A_{ES} L_{ES}$
        \STATE $LVEF = \frac{V_{ED} - V_{ES}}{V_{ED}} \times 100\%$
        \STATE $LVEF_{calib} = 0.6465 \times LVEF + 23.2882$
        
        \vspace{-0.1cm}
        \item[] \hrulefill 
        \item[] \textbf{Step 3: Response Generation}
        \vspace{-0.2cm}
        \item[] \hrulefill
        \STATE $\text{Tools Execution Results} \leftarrow LVEF, \hat{L}(t), \hat{A}(t)$
        \STATE $R \leftarrow \text{Summarizer}(Q, \text{Tools Execution Results})$ 
        
        \STATE \textbf{return} $V_{A4C-Seg}, V_{PSAX-Seg}, L(t), A(t), LVEF, R$
    \end{algorithmic}
\end{algorithm}

\subsection{Tool Segmentaion: Domain-Adaptive SAM3}

To achieve precise left ventricular segmentation, we employ the recently proposed Segment Anything Model 3 (SAM3)\cite{carion2025sam,xu2026ultrasam3} by Meta as our foundation segmentation model. Compared to traditional methods relying on spatial coordinates (points) or initial masks as interactive prompts\cite{10385698,zhong2025prosegdiff,wang2026h2al,lan2026reco}, SAM3 proposes a text-prompted segmentation paradigm. The rationale for selecting this model as our core component is twofold: First, natural language-driven segmentation is operationally more intuitive and precise, avoiding tedious pixel-level interactions; second, its robust semantic generalization capability preserves substantial scalability for the system's future diagnostic expansion into other cardiac anatomical structures.

In practice, we perform domain adaptation training on SAM3 specifically for pediatric echocardiography, utilizing the expert-annotated ground truth masks provided by the EchoNet-Pediatric dataset. The experiments are deployed on a hardware platform equipped with 4 × RTX 4090 GPUs, and the model is trained for a total of 15 epochs. We ultimately select the weight from the 5th epoch, which yields the best performance, to serve as \textbf{EchoPed-SAM3}. The fine-tuned model demonstrates exceptional segmentation accuracy on the test set, achieving an $\text{IoU}$ of 0.846 and a $\text{Dice}$ of 0.915. 


\subsection{Tool Calculation: Cardiac Cycle Localization and LVEF Linear Calibration}

After acquiring the high-precision segmentation mask videos from the dual-view echocardiography, we extract the temporal variation sequences of the mask morphological features, namely the major axis length signal $L(t)$ from the apical 4-chamber (A4C) view and the cross-sectional area signal $A(t)$ from the parasternal short-axis (PSAX) view. Considering that the inherent speckle noise in ultrasound images may cause signal fluctuations, we employ a Savitzky-Golay filter to smooth $L(t)$ and $A(t)$, obtaining the smoothed morphological curves $\hat{L}(t)$ and $\hat{A}(t)$. Subsequently, we perform peak and valley detection on the smoothed curves based on the Dynamic Prominence algorithm (set to 10\% of the signal range). Since the ED of the heart corresponds to the maximum volume and morphology, and the ES corresponds to the minimum, we use this to precisely locate the set of end-diastolic keyframes $\{t_{ED}^{(i)}\}$ and end-systolic keyframes $\{t_{ES}^{(i)}\}$ in each complete cardiac cycle, thereby generating mask variation curves with annotated ED and ES nodes. To improve diagnostic robustness, the framework extracts the values from all matched cycles and calculates their means to obtain the final representative morphological values $L_{ED}, L_{ES}$ and $A_{ED}, A_{ES}$, which are then used to initially calculate the predicted ejection fraction $LVEF_{pred}$ via the 5/6 Area-Length method.

Although the 5/6 Area-Length method based on geometric models possesses high interpretability, the directly calculated absolute values often exhibit systematic biases due to the imaging limitations of 2D echocardiography. According to the relevant guidelines of the American Society of Echocardiography (ASE) and authoritative theories\cite{lang2015recommendations}, this deviation primarily originates from two aspects: First is "Apical Foreshortening", where 2D cross-sections often lead to an underestimation of the left ventricular major axis length, which in turn causes a systematic overestimation of ejection fraction variability. This requires a slope coefficient of less than 1 for convergence correction. Second is "Boundary Definition Differences", where automated segmentation models (such as SAM3) tend to smooth edges and exclude complex trabecular structures, whereas manual annotations often include them within the blood pool. This difference in volumetric definition results in a constant offset. Therefore, we fit a set of calibration parameters via data-driven linear regression on the training set, applying the linear calibration formula $LVEF_{calib} = 0.6465 \times LVEF_{pred} + 23.2882$ to the initial predicted values. This step effectively aligns the physical measurement results with clinical expert annotations, not only correcting the inherent systematic geometric and visual errors of 2D ultrasound but also ultimately yielding a more accurate and reliable diagnostic value for the ejection fraction.

\subsection{Multi-Agent Collaboration and Response Generation}

We employ GPT-4o as the foundation LLM to construct a collaborative multi-agent diagnostic network. The central scheduling agent (Manager) receives the user's instructions and dual-view video inputs, autonomously planning and invoking the segmentation and calculation tools to acquire quantitative data. Upon obtaining the precise $LVEF$ and the cardiac cycle curves with explicitly annotated end-diastolic ($ED$) and end-systolic ($ES$) nodes, the framework distributes these multimodal results to downstream agents for in-depth interpretation. Specifically, the generation of the high-quality, traceable diagnostic report is collaboratively accomplished by a summarizing agent (Summarizer) responsible for the final response. All agents above are based on the GPT-4o, with their specific clinical roles and diagnostic perspectives constrained by meticulously designed System Prompts.

\begin{table*}[!ht]
  \centering
  \resizebox{\textwidth}{!}{
  \begin{tabular}{lp{5cm}p{5.5cm}p{4cm}}
    \toprule
    \textbf{Medical Task} & \textbf{Example User Instruction} & \textbf{Invoked Tools} & \textbf{Agent Output} \\
    \midrule
    \textbf{QA} & ``What is the normal LVEF threshold for a pediatric patient?'' & None \newline (Relies on LLM internal knowledge) & Direct textual response \\
    \midrule
    \textbf{Segmentation} & ``Please extract the left ventricular masks from the dual-view echocardiograms.'' & \textbf{Segmentation:} Segmentation by Domain-Adapted SAM3(EchoPed-SAM3) & Masked echocardiogram videos ($V_{A4C-Seg}$, $V_{PSAX-Seg}$) \\
    \midrule
    \textbf{Report Generation} & ``Here are the case files, please evaluate the LVEF and give a diagnostic report.'' & \textbf{Segmentation:} EchoPed-SAM3 \newline \textbf{Calculation:} Geometric LVEF calculation & LVEF, cardiac cycle curves, and diagnostic report \\
    \bottomrule
  \end{tabular}
  }
  \caption{Detailed descriptions of the specific medical tasks, example user instructions, invoked tools, and corresponding outputs.}
  \label{tab:tasks_tools}
\end{table*}

\begin{table*}[!ht]
  \centering
  \resizebox{0.9\linewidth}{!}{
  \begin{tabular}{lccccccc}
    \toprule
    Method & MAE $\downarrow$ & RMSE $\downarrow$ & $R^2$ $\uparrow$ & MAPE $\downarrow$ & Pearson $r$ $\uparrow$ & AUC (50\%) $\uparrow$ & AUC (55\%) $\uparrow$ \\
    \midrule
    CLIP & 26.18 & 28.03 & -5.203 & 0.433 & 0.107  & 0.602 & 0.548 \\
    BiomedCLIP & 22.89 & 24.24 & -3.639 & 0.398 & -0.115 & 0.390 & 0.475 \\
    EchoCLIP & 10.31 & 13.32 & -0.402 & 0.182 & 0.551 & 0.788 & 0.739 \\
    EchoNet & 6.07 & \underline{8.30} & \underline{0.456} & 0.141 & \underline{0.730} & 0.882 & 0.850 \\
    Echo-Copilot(based on EchoPrime) & \underline{5.64} & 8.37 & 0.447 & 0.143 & 0.728 & \underline{0.921} & \underline{0.857} \\
    EchoPrime & \underline{5.64} & 8.37 & 0.447 & 0.143 & 0.728 & \underline{0.921} & \underline{0.857} \\
    \midrule
    Ours (w/o Calib.) & 6.54 & 9.07 & 0.351 & \underline{0.116} & \textbf{0.776} & \textbf{0.974} & \textbf{0.896} \\
    \textbf{Ours (Calibrated)} & \textbf{5.16} & \textbf{7.10} & \textbf{0.602} & \textbf{0.111} & \textbf{0.776} & \textbf{0.974} & \textbf{0.896} \\
    \bottomrule
  \end{tabular}
  }
  \caption{Performance comparison of different methods for $LVEF$ prediction on the EchoNet-Pediatric dataset. The best results are highlighted in \textbf{bold}, and the second-best results are \underline{underlined}.}
  \label{tab:ef_results}
\end{table*}

\section{Experiments}



\subsection{Dataset and Evaluation Metrics}

We conduct experiments on the EchoNet-Pediatric dataset using its original splits. Since the 5/6 Area-Length method requires paired dual-view inputs, we reconstruct the test set by matching VisitIDs, resulting in 374 paired A4C and PSAX studies. Performance is evaluated using MAE, RMSE, $R^2$, Pearson $r$, and MAPE for LVEF estimation, together with AUC at the 50\% and 55\% thresholds.

\subsection{Main Results}

Table~\ref{tab:ef_results} compares EchoPed-Agent with general vision-language models, echocardiography-specific foundation models, and the video regression model. The foundation models are evaluated using their official pretrained weights on A4C and PSAX views, while EchoNet is trained separately on both views and the predictions are averaged. General-purpose models perform poorly because they lack effective spatiotemporal modeling of echocardiograms, whereas ultrasound-specific methods achieve substantially better results. Nevertheless, the calibrated EchoPed-Agent attains the best overall performance, with an MAE of 5.16, RMSE of 7.10, $R^2$ of 0.602, and AUCs of 0.974 and 0.896 at the 50\% and 55\% thresholds, respectively. Removing linear calibration mainly degrades absolute-value metrics such as MAE and $R^2$ because of systematic 2D imaging biases, while Pearson $r$ and both AUCs remain unchanged at 0.776, 0.974, and 0.896. This shows that the traceable 5/6 Area-Length pipeline already preserves the relative severity and contraction trends, whereas calibration primarily aligns the physical estimates with the clinical annotation scale.

\begin{figure*}[!ht]
	\centering
	\begin{minipage}{0.9\linewidth}
		\centering
		\includegraphics[width=\linewidth]{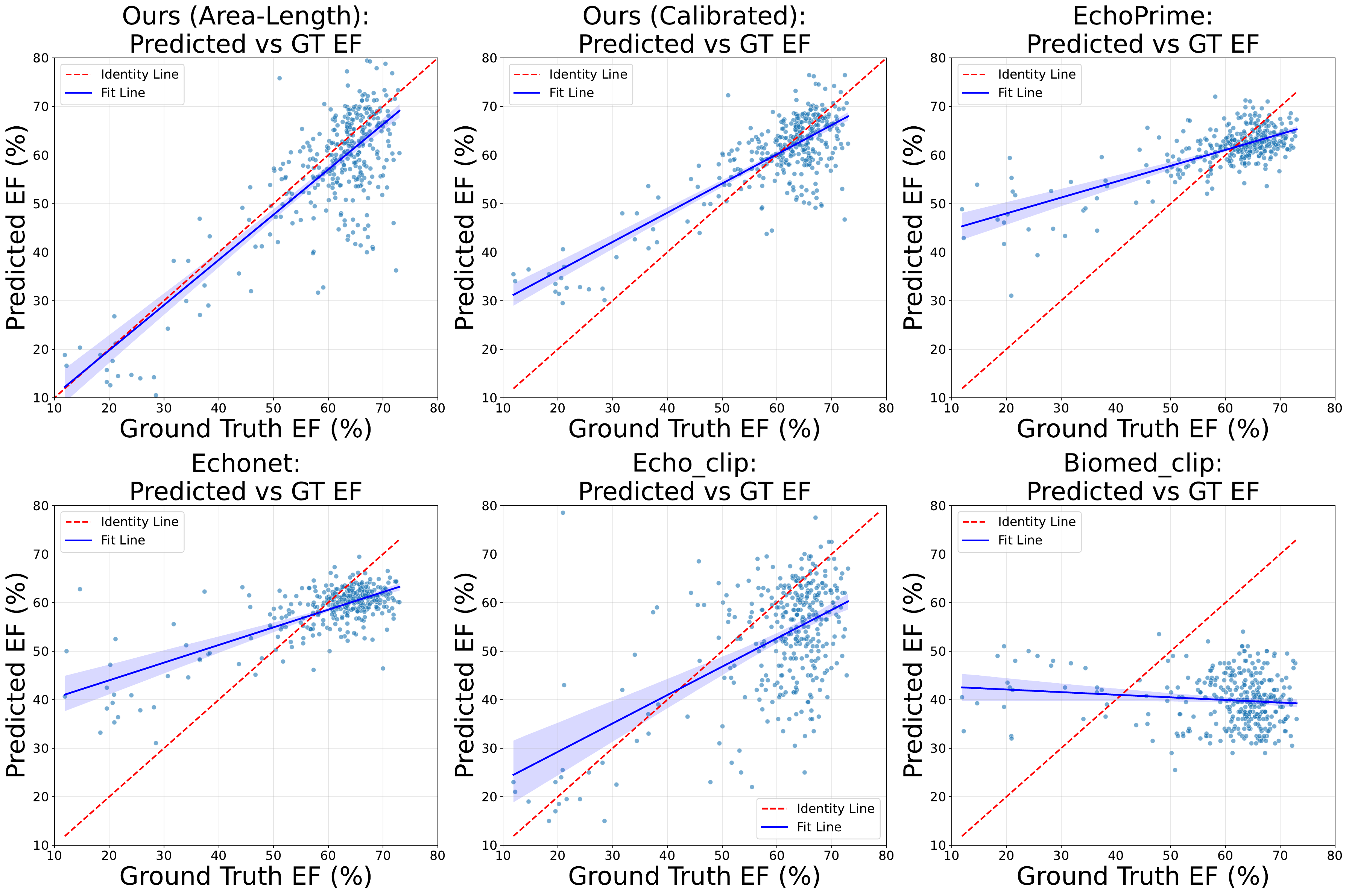}
	\end{minipage}
	\caption{Scatter plots illustrating the distribution of Predicted EF versus Ground Truth EF across different methods. The red dashed line represents the ideal identity line, while the blue solid line indicates the linear fitting trend.}
	\label{fig_scatter}
\end{figure*}

\begin{figure}[!ht]
	\centering
	\begin{minipage}{\linewidth}
		\centering
		\includegraphics[width=\linewidth]{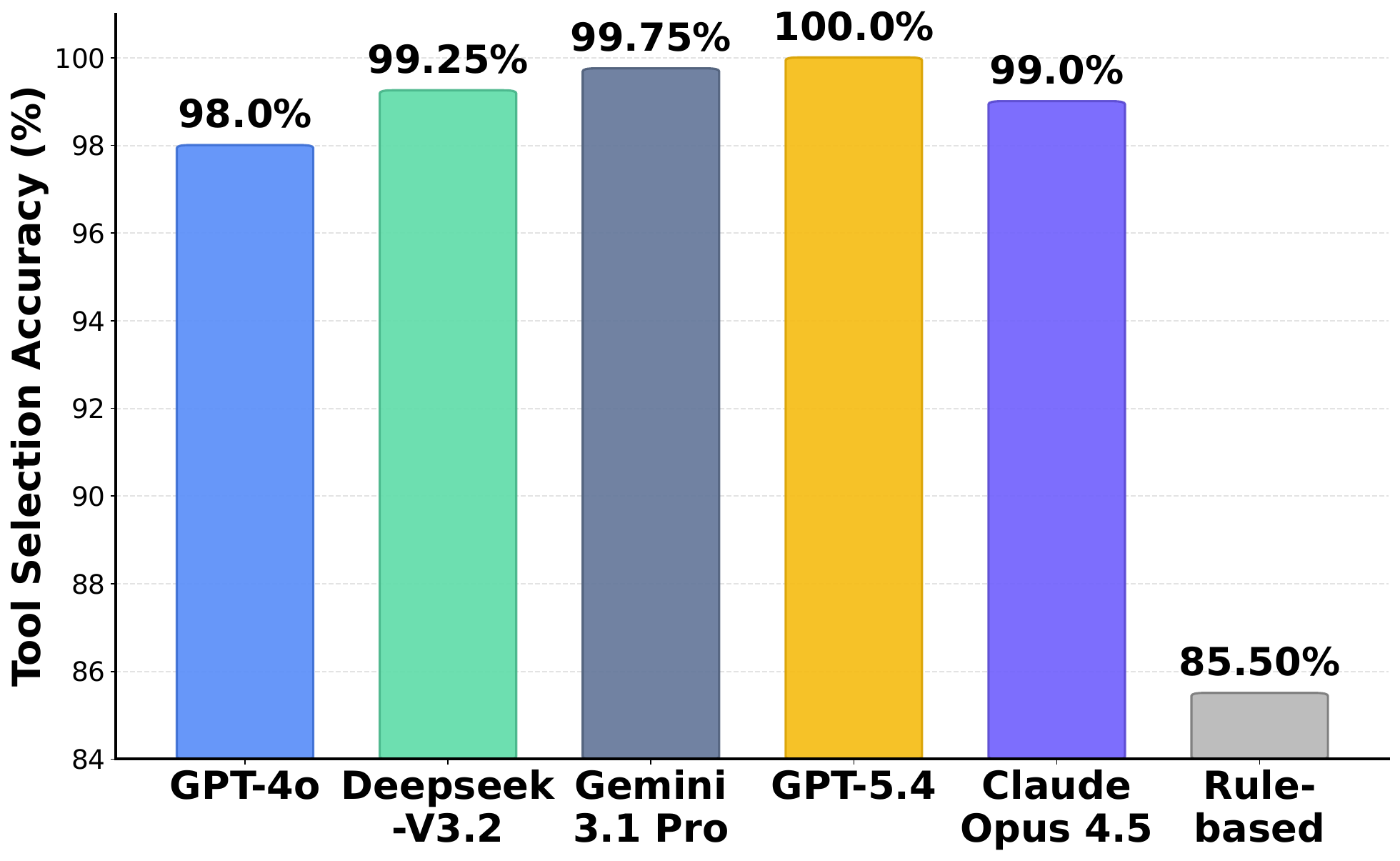}
	\end{minipage}
	\caption{Comparison of tool selection accuracy across different methods in the intent routing evaluation.}
	\label{fig_tool}
\end{figure}

\subsection{Scatter Plot Analysis}

Figure~\ref{fig_scatter} compares predicted and expert-annotated EF values across clinical ranges to examine regression to the mean. Unlike black-box regression baselines, the uncalibrated Area-Length pipeline yields a fitting line nearly parallel to the identity line, preserving ventricular contraction trends across the EF range and sensitivity to severe dysfunction. Its larger dispersion arises mainly from 2D echocardiographic biases (e.g., apical foreshortening) and the amplification of segmentation errors through geometric calculation. Linear calibration corrects this scale mismatch, reducing MAE and RMSE to 5.16 and 7.10, respectively, while preserving Pearson $r$ and AUC, thereby improving absolute EF accuracy without compromising diagnostic discrimination.



\begin{figure*}[!ht]
	\centering
	\begin{minipage}{\linewidth}
		\centering
		\includegraphics[width=\linewidth]{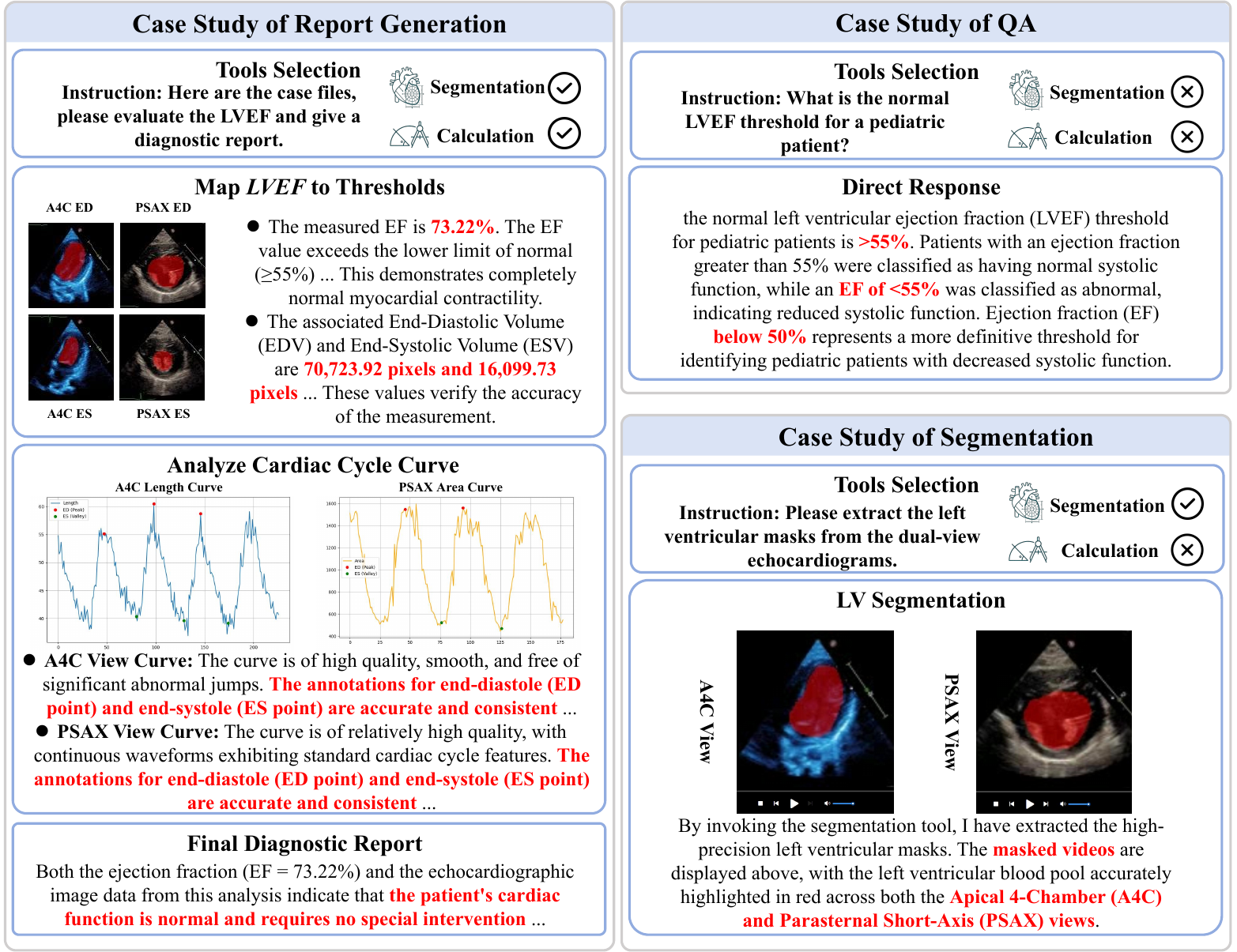}
	\end{minipage}
	\caption{Case Study.}
	\label{fig_case_study}
\end{figure*}

\subsection{Segmentation Ablation Study}

To assess the contribution of the segmentation module, we compare EchoPed-SAM3 with alternative segmentation methods under the same LVEF estimation pipeline, keeping cardiac-cycle localization, 5/6 Area-Length calculation, and linear calibration unchanged. We include Chan-Vese\cite{chan2001active} and GraphCut\cite{boykov2001interactive} as classical computer vision baselines and U-Net\cite{ronneberger2015u} as a supervised deep learning baseline. As shown in Table~\ref{tab:cv_based_comparison}, EchoPed-SAM3 achieves the best performance, with an MAE of 5.16 and AUCs of 0.974 and 0.896 at the 50\% and 55\% thresholds, respectively. These results demonstrate that the performance gains stem not only from geometric EF estimation but also from the high-quality, temporally consistent ventricular masks produced by EchoPed-SAM3.

\begin{table}[!ht]
\centering
\renewcommand{\arraystretch}{1.15}
\resizebox{\columnwidth}{!}{%
\begin{tabular}{lccc}
\toprule
\textbf{Segmentation Module} &
\textbf{MAE $\downarrow$} &
\textbf{AUC (50\%) $\uparrow$} &
\textbf{AUC (55\%) $\uparrow$} \\
\midrule
Chan-Vese (CV-based) & 7.45 & 0.567 & 0.551 \\
GraphCut (CV-based) & 7.57 & 0.722 & 0.613 \\
U-Net (supervised) & 7.56 & 0.585 & 0.538 \\
Ours (EchoPed-SAM3) & \textbf{5.16} & \textbf{0.974} & \textbf{0.896} \\
\bottomrule
\end{tabular}%
}
\caption{Comparison with classical CV-based and supervised segmentation baselines under the same pipeline as ours.}
\label{tab:cv_based_comparison}
\end{table}

\subsection{Evaluation of Tool Selection}

To evaluate the effectiveness of the Manager Agent's tool selection mechanism, we construct a test set of 400 clinical queries generated by GPT-5.4\cite{singh2025openai}, covering QA, segmentation, and report generation tasks. We compare a simple rule-based router with several large language models, including GPT-4o\cite{hurst2024gpt}, Deepseek-V3.2\cite{liu2024deepseek}, Gemini 3.1 Pro\cite{team2023gemini}, GPT-5.4, and Claude Opus 4.5\cite{anthropic2025system}. As shown in Figure \ref{fig_tool}, the rule-based method achieved 85.50\% accuracy, while all LLM-based routers exceeded 98\%, with GPT-5.4 achieving the highest accuracy of 100.0\%, followed by Gemini 3.1 Pro at 99.75\%, Deepseek-V3.2 at 99.25\%, Claude Opus 4.5 at 99.0\%, and GPT-4o at 98.0\%. These results indicate that, although fixed keyword rules provide a transparent baseline, LLM-based routing is substantially more robust to diverse clinical expressions. The consistently high performance across different models further demonstrates that the clearly defined tool descriptions and system prompts enable reliable and model-agnostic task routing within EchoPed-Agent.


\begin{table}[!ht]
\centering
\renewcommand{\arraystretch}{1.15}
\begin{tabular}{lc}
\toprule
\textbf{Evaluation Criterion} & \textbf{Score (1--5)} \\
\midrule
Clinical correctness & 4.8 \\
Evidence grounding & 4.5 \\
Clinical readability/usefulness & 3.9 \\
\bottomrule
\end{tabular}
\caption{Blinded expert evaluation of sampled diagnostic reports.}
\label{tab:expert_report_eval}
\end{table}



\subsection{Case Study and Expert Evaluation}

Figure~\ref{fig_case_study} illustrates the clinical traceability, dynamic tool selection, and report quality of EchoPed-Agent across QA, segmentation, and report generation. The framework relies on internal knowledge for QA, invokes only the segmentation tool for mask extraction, and employs the complete pipeline for report generation, integrating LVEF estimation, pediatric threshold comparison, and cardiac-cycle analysis into an evidence-based diagnostic summary. We conduct a blinded expert review of 45 out of 374 paired cases using proportional stratified sampling with minimum quotas across $\mathrm{EF}<50\%$, $50\%\leq\mathrm{EF}<55\%$, and $\mathrm{EF}\geq55\%$. The full dataset distribution is 11.0\%/6.1\%/82.9\%, while the sampled subset contains 8/7/30 cases (17.8\%/15.6\%/66.7\%). As shown in Table~\ref{tab:expert_report_eval}, the reports achieve high clinical correctness and evidence grounding, with favorable clinical readability and usefulness. These findings demonstrate the framework's ability to generate traceable and clinically coherent diagnostic reports.



\section{Conclusion}

In this paper, we propose EchoPed-Agent, a traceable multi-agent framework that significantly advances the automated assessment of pediatric echocardiograms. By replacing opaque black-box regression with a transparent pipeline combining domain-adapted segmentation and the clinical $5/6$ Area-Length method, our approach mitigates the "regression to the mean" phenomenon and achieves best diagnostic accuracy. This provides clinicians with traceable diagnostic reports.


\section*{Acknowledgments}

This work was supported by the National Natural Science Foundation of China under Grant 62676071, in part by the Fundamental Research Funds for the Central Universities under Grant DUTZD25239, DUT24ZD124.




\bibliography{aaai2027}


\end{document}